\documentclass[10pt,twocolumn,letterpaper]{article}

\usepackage[pagenumbers]{cvpr} 

\definecolor{cvprblue}{rgb}{0.21,0.49,0.74}
\usepackage[pagebackref,breaklinks,colorlinks,allcolors=cvprblue]{hyperref}
\usepackage{booktabs}
\usepackage{multirow}
\usepackage{adjustbox}
\usepackage[table]{xcolor}
\usepackage{array}
\usepackage[most]{tcolorbox}
\usepackage{fancyvrb}

\def\confName{CVPR}
\def\confYear{2027}

\title{DexWAM: Learning General Dexterous World Action Model \\ from Egocentric Human Data}

\author{
Ruowen Zhao$^{1,2}$, Rongxu Cui$^{2}$, Jingrui Pang$^{1}$, Zuyan Liu$^{1}$,  Jiangfeng Liu$^{2}$, 
Jiahui Tian$^{2}$,\\ Shuhe Huang$^{1,2}$, Chengwen Zhang$^{1}$, Chendong Xiang$^{1,2}$,  Kai Ma$^{1,2}$, Hengkai Tan$^{1,2}$, Jun Zhu$^{1,2}$ \\
[0.2em]
$^{1}$Tsinghua University \quad
$^{2}$ShengShu \quad \\
[0.2em]
\textbf{Project Page:} \url{https://zhaorw02.github.io/DexWAM} \\
[0.2em]
\textbf{Code:} \url{https://github.com/zhaorw02/DexWAM} \\
}

\usepackage{float}

\makeatletter
\g@addto@macro\@maketitle{%
    \vspace{-6pt}
    \begin{minipage}{\textwidth}
        \centering
        \includegraphics[width=\textwidth]{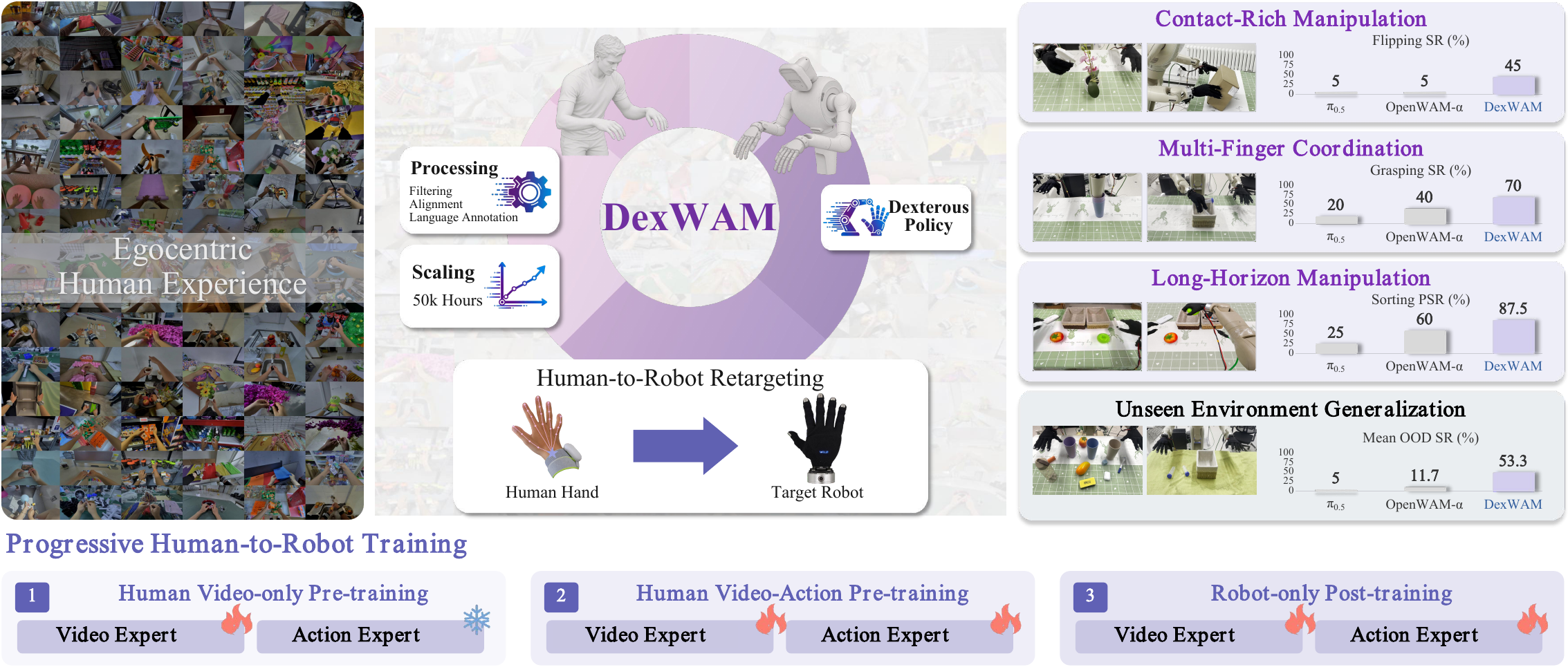}
        \captionsetup{hypcap=false}
        \captionof{figure}{\textbf{Overview of DexWAM.} DexWAM learns a general dexterous world action model (WAM) from large-scale egocentric human experience through a three-stage training framework. To enable effective human-to-robot transfer, human demonstrations undergo filtering, retargeting to robot hand kinematics, alignment, and hierarchical language annotation. DexWAM achieves strong performance across diverse manipulation tasks and generalizes to unseen environments, consistently outperforming strong VLA and WAM baselines. }
        \label{fig:teaser}
        \captionsetup{hypcap=true}
    \end{minipage}
    \vspace{15pt}
}
\makeatother

\begin{document}

\maketitle

\begin{abstract}
Learning generalist dexterous policies requires large and diverse manipulation data, yet collecting real-robot demonstrations at scale remains expensive and difficult. In contrast, egocentric human demonstrations offer a scalable source of supervision, but are often noisy and suboptimal for dexterous robot learning. To address this issue, we develop an efficient data curation pipeline that transforms raw human data into high-quality dexterous manipulation demonstrations through filtering, retargeting, alignment and hierarchical language annotation. Building on this dataset, we present \textbf{DexWAM}, a general world action model pretrained on over 50K hours of egocentric human data within a unified representation space and fine-tuned for downstream dexterous robot control. We further introduce post-training strategies, including multi-view adaptation, random wrist-view dropout, and training-time RTC, to reduce the observation mismatch and enable smooth real-time execution. Extensive experiments on diverse in-domain and out-of-domain tasks show that DexWAM consistently outperforms strong baselines and generalizes well to unseen scenes. Our results validate the effectiveness of large-scale egocentric human pre-training for learning generalist dexterous robot policies with limited robot supervision. Project page: \url{https://zhaorw02.github.io/DexWAM}.
\end{abstract}

\section{Introduction}
Dexterous manipulation is essential for enabling robots to perform fine-grained and contact-rich interactions beyond the capabilities of parallel grippers. Recent advances ~\cite{mandi2025dexmachina,mao2026omnihoi,wang2026dexagent,nair2022r3m,chen2026dex} have demonstrated impressive dexterous behaviors through simulation-based reinforcement learning, often combined with hand-object reconstruction, retargeting, and physics refinement. Despite strong performance on individual manipulation skills, these methods remain limited in task and object coverage and constrained by the sim-to-real gap. In contrast, directly performing supervised learning with real-robot data avoids sim-to-real transfer and supports more complex and varied tasks. However, scaling to general-purpose dexterous manipulation requires large and diverse robot datasets, while collecting such data remains challenging due to the high cost and limited reliability of robotic hardware.

Fortunately, large-scale ego-human demonstrations offer a scalable alternative to costly robot teleoperation trajectories. Recent efforts~\cite{zheng2026egoscale,bi2026motus2,yang2025egovla,li2025vitra,lin2026egowild2dex,naturewill2026natura1} have explored leveraging large-scale in-the-wild human videos for policy pretraining or task-aligned human-robot mid-training. However, transferring such experience to robots presents challenges. First, raw egocentric videos are noisy and often lack reliable language and action annotations, making systematic curation essential for effective robot learning~\cite{zhong2026egosteer}. Second, visual dynamics in egocentric videos are affected by both manipulation and head motion~\cite{li2026egowam}. Even when the manipulation is unchanged, different head movements can produce different future observations, making egocentric visual dynamics less stable than those from fixed robot cameras. Moreover, robot post-training often involves additional wrist views that are absent from human pretraining, resulting in multi-view observation mismatch that can hinder effective transfer.

To bridge this gap, we first develop an egocentric data pipeline that transforms in-the-wild egocentric videos into high-quality, structured training data. By integrating filtering, retargeting to robot hand kinematics, and language labeling, the pipeline aligns visual observations, world-frame hand trajectories, camera calibration, and segmented textual instructions, yielding a diverse corpus of over 50K hours of human manipulation data. Building on this curated dataset, we present \textbf{DexWAM}, a general world action model~\cite{ye2026world} for dexterous manipulation pretrained using a canonical action representation~\cite{yuan2026qwen} consisting of camera-frame delta wrist poses and absolute finger joint commands. We adopt a progressive human-to-robot training scheme to learn broad priors over hand motion and its visual consequences. To model the effect of head motion on visual dynamics, we further include camera extrinsic changes in the unified action space for human pretraining. During robot post-training, we introduce multi-view encoding and training strategies to reduce the observation mismatch while preserving the pretrained manipulation priors. Finally, we also incorporate real-time action chunking to support smooth robot execution and mitigate motion jitter caused by inference latency.

Empirically, DexWAM achieves strong performance across a diverse set of real-world dexterous manipulation tasks, consistently outperforming strong VLA and WAM baselines such as ~\cite{intelligence2025pi_,wang2026openwam}. It also shows promising zero-shot generalization to unseen scenes. Furthermore, systematic evaluations validate the importance of large-scale high-quality egocentric pretraining, as well as key design choices in the action representation and robot post-training strategy.

Overall, our contributions are:
\begin{itemize}
    \item We introduce an egocentric data pipeline that curates a fully-annotated pretraining corpus of over 50K hours, covering diverse daily behaviors and everyday objects.
    \item We propose \textbf{DexWAM}, a general world action model for dexterous manipulation, together with a progressive human-to-robot training scheme that transfers broad human manipulation priors to dexterous robots.
    \item Across various real-world tasks, we demonstrate the benefits of human pretraining for few-shot adaptation to both in-domain and out-of-domain downstream dexterous tasks, and validate the effectiveness of key model designs.
\end{itemize}

\begin{figure*}[t]
    \centering
    \includegraphics[width=\textwidth]{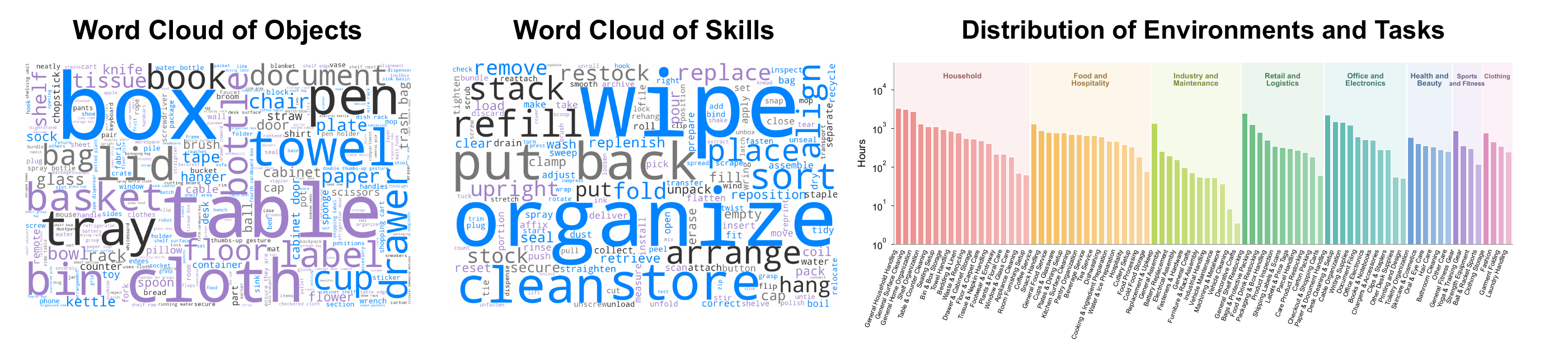}
    \vspace{-0.6cm}
    \caption{\textbf{Distribution analysis of pre-training dataset.} We present the distribution and frequencies of representative manipulation skills in the pre-training dataset, highlighting its coverage of a wide range of dexterous interactions beyond simple pick-and-place tasks.}
    \label{fig:dataset}
\end{figure*}

\section{Related Work}

\subsection{World Action Models}
Building on advances in video generative models~\cite{wan2025,ali2025world}, World–Action Models (WAMs) integrate future visual prediction with action generation, jointly modeling visual dynamics and robot control~\cite{ye2026world,li2026causal,yuan2026fast,wang2026openwam,bi2026motus,bi2026motus2,team2026motubrain,zhou2026tau_0,kim2026cosmos,liao2026genie,ni2026gigaworld,huang2026long,liu2026ge,guo2026videopredictionpolicy2,ma2026dit4dit,nvidia2026gr00t2,hu2024video,vidar2025,zhao2026gem}. For example, Motus~\cite{bi2026motus} combines pretrained video, vision–language, and action experts. DreamZero~\cite{ye2026world} adapt bidirectional video backbones to causal control, while Fast-WAM~\cite{yuan2026fast} demonstrates that video prediction can serve as a co-training signal without requiring future-video decoding at inference. However, existing WAMs primarily focus on arm–gripper systems, leaving dexterous manipulation comparatively underexplored. Unlike grippers, dexterous hands require coordinated multi-finger control to manage contact and in-hand object motion, introducing intricate dependencies between hand actions and object dynamics that are difficult to capture through joint visual–action modeling.

\subsection{Robot Learning from Human Data}

Egocentric human videos~\cite{hoque2026egodex,punamiya2026egoverse,grauman2024ego} provide a scalable source of supervision for robot learning, offering rich priors on object interactions and task dynamics beyond the scale of robot data. Recent work~\cite{beingbeyond2025beingh0,wang2026ego2robot,naturewill2026natura1,dyna2026dyna2,ma2026openhumanwam} uses large-scale in-the-wild human videos for policy pre-training, providing broad human interaction experience that can be transferred to robot manipulation. Other methods~\cite{zheng2026egoscale,lin2026egowild2dex,cai2025n,jiang2026robottt,kim2026ego,beingbeyond2026beingh08,li2026egowam,wang2026humanego,wang2023mimicplay,niu2026egox} incorporate human data during mid-training through task-aligned human-robot demonstrations or motion-based supervision to reduce the human-robot domain gap. Another set of methods directly conditions policies on human video demonstrations as task prompts~\cite{zhou2026zero,wamttt2026,skild2026s1,generalist2026gen15,chen2026robots,jain2024vid2robot}. However, existing approaches often introduce an additional mid-training stage that jointly optimizes on human and robot data, which increases dependence on carefully constructed cross-embodiment datasets. We instead directly transfer large-scale egocentric human pre-training to dexterous robot control with minimal robot supervision, where the model captures both global wrist motion and fine-grained multi-finger articulation from human demonstrations.

\subsection{Dexterous manipulation}

Dexterous manipulation aims to achieve human-like, fine-grained manipulation skills beyond the capabilities of low-DoF end effectors. Simulation-based approaches~\cite{wang2026dexagent,paliwal2026doasido,chen2026dexterous,mu2026deximit, zhang2026unidex,sharma2026one,qin2022dexmv,shaw2023videodex,zhang2026dexora,zhang2026opendexgrasp,pi2026dexseed} learn dexterous manipulation policies through reinforcement learning or reconstruct 3D hand–object interactions from human videos and retarget them to robot embodiments for further refinement. Although these methods can learn contact-rich skills, scaling to diverse objects and tasks often requires extensive reward design, reconstruction, or simulation, while real-world deployment remains limited by the sim-to-real gap. To learn more directly from human demonstrations, another line of work ~\cite{kareer2025egomimic,zheng2026egoscale,yang2025egovla,zhong2026egosteer,fu2025metis,li2025vitra,tao2025dexwild} aligns human and robot representations to learn manipulation policies from egocentric human demonstrations. Through human data pretraining or human–robot co-training, these approaches exploit rich human experience for cross-embodiment skill transfer. Building on this paradigm, we propose a multi-stage framework for dexterous manipulation that transfers human skills through human-only pretraining and robot-only post-training with targeted adaptation.

\section{Method}

\subsection{Overview}
In this section, we first present an overview of egocentric human data processing pipeline in Sec.~\ref{sec:data}. We then present DexWAM architecture and its training recipe on this dataset in Secs.~\ref{sec:model} and~\ref{sec:training}, respectively.

\subsection{Egocentric Human Dataset} \label{sec:data}

\begin{figure*}[t]
    \centering
    \includegraphics[width=\linewidth]{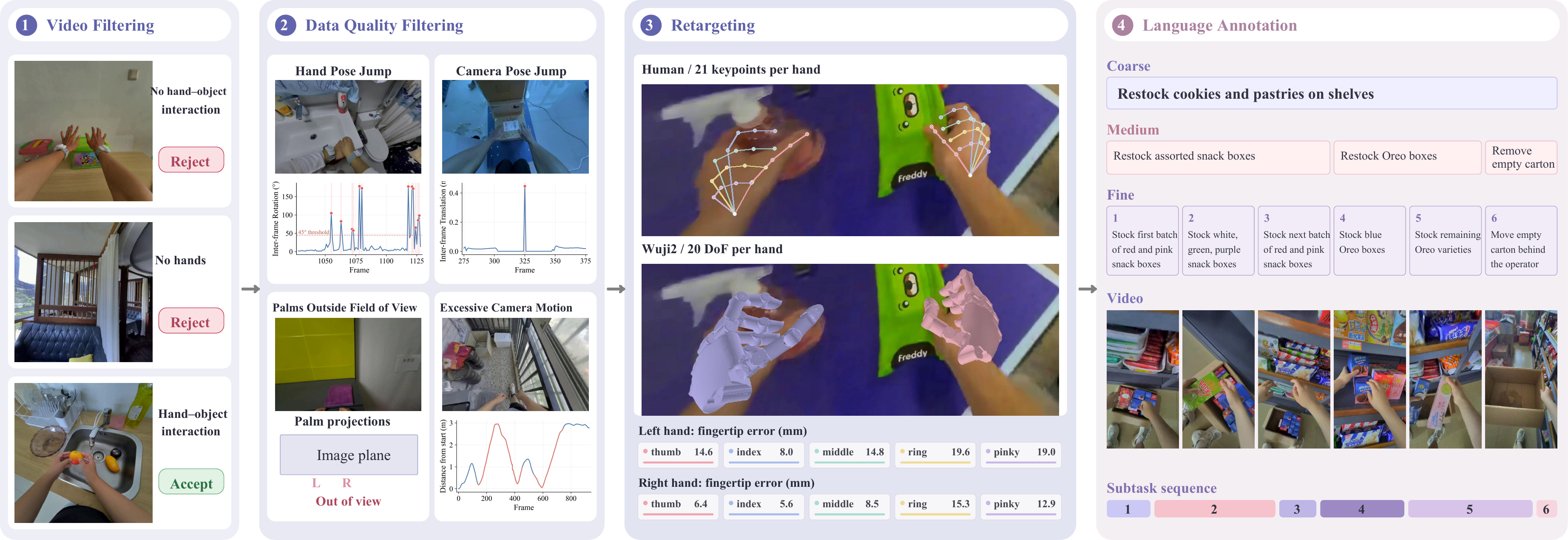}
    \vspace{-0.5cm}
    \caption{\textbf{Egocentric human data processing pipeline.} We first select videos containing hand-object interactions and filter trajectories based on hand and camera pose discontinuities, hand visibility, and excessive camera motion. Human hand keypoints are then retargeted to the Wuji2 joint action space, and fingertip position and direction errors are evaluated to assess retargeting quality. Finally, videos are segmented into subtasks and annotated with hierarchical language instructions at coarse, medium, and fine levels.}
    \label{fig:pipeline}
\end{figure*}

We construct our pre-training corpus from a large-scale in-house collection of skill-rich egocentric human manipulation sequences spanning diverse actions, objects, and environments. Each sequence is accompanied by estimated hand pose and camera annotations. However, the raw data suffer from inconsistent annotation quality, hand occlusions, viewpoint shifts, temporal misalignment, and unreliable motion estimates. As shown in Fig.~\ref{fig:pipeline}, we build a unified pipeline for quality filtering, standardization, and language annotation, yielding approximately 50k hours of data for large-scale pre-training. Fig.~\ref{fig:dataset} illustrates the dataset distribution.

\subsubsection{Data Curation and Pre-Processing}
We first verify the completeness of data, including hand poses, camera calibration, and video recordings, and check temporal alignment and pose validity. We then filter out low-quality videos without clear hand-object interactions. For the remaining data, we perform trajectory-level quality control to detect abrupt changes in hand and camera poses using predefined thresholds. Specifically, we detect wrist pose discontinuities with inter-frame translation above 0.1 m or rotation above $45^\circ$, and a robust MAD score above 8. We further discard episodes with a maximum camera displacement exceeding 3 m from the initial position, which may indicate large-scale locomotion or camera tracking errors. To assess hand visibility, we project the palm positions of both hands onto the image plane and mark frames as invalid when either palm falls outside the field of view. We then combine these criteria into frame-level validity masks and discard episodes with more than 2\% invalid frames. 

\subsubsection{Human Action Representation}
To construct a unified action representation for large-scale pretraining and downstream robot execution, we first transform wrist poses into the SLAM world frame and encode them using 3D positions and 6D rotation representations. To align human and robot kinematics, we then retarget the 21 human hand keypoints to high-DoF dexterous hand joint space through an optimization-based procedure that enforces joint limits and kinematic constraints while preserving hand-object interaction consistency~\cite{zheng2026egoscale}. We use the 20-DoF joint space of the Wuji2 hand as our default hand action space, which retains human finger articulation and matches the control interface of our target robot. Finally, we post-filter the retargeted actions by checking for discontinuities in wrist poses and finger joint angles, as well as fingertip position and direction errors introduced by retargeting. We identify joint-angle changes of at least \(0.5\,\mathrm{rad}\), maximum fingertip errors above \(90\,\mathrm{mm}\) or mean errors above \(40\,\mathrm{mm}\), and direction errors above \(60^\circ\). We combine these checks with the previous validity masks across both hands and discard episodes with at least 5\% invalid frames.

\subsubsection{Language Annotation}
The raw videos are typically long and contain multiple manipulation skills, but their original instructions provide only coarse task descriptions. We therefore use Qwen3.7-plus~\cite{qwen37plus} to segment each video at skill transitions and generate coarse-to-fine hierarchical language annotations. These annotations range from high-level task goals to detailed descriptions of individual hand actions and bimanual coordination, enabling downstream policies to follow instructions at different levels of abstraction. Based on these annotations, we assign each episode an atomic action category and a primary object to analyze the diversity of manipulation skills and objects in the pre-training dataset. We further refine temporal annotations by identifying excessively long trailing segments, particularly those describing inactivity or non-manipulation actions. These segments are removed from the annotations, and the remaining boundaries are adjusted, with the final valid segment extended to the end of the video.

\begin{figure*}[t]
    \centering
    \includegraphics[width=\textwidth]{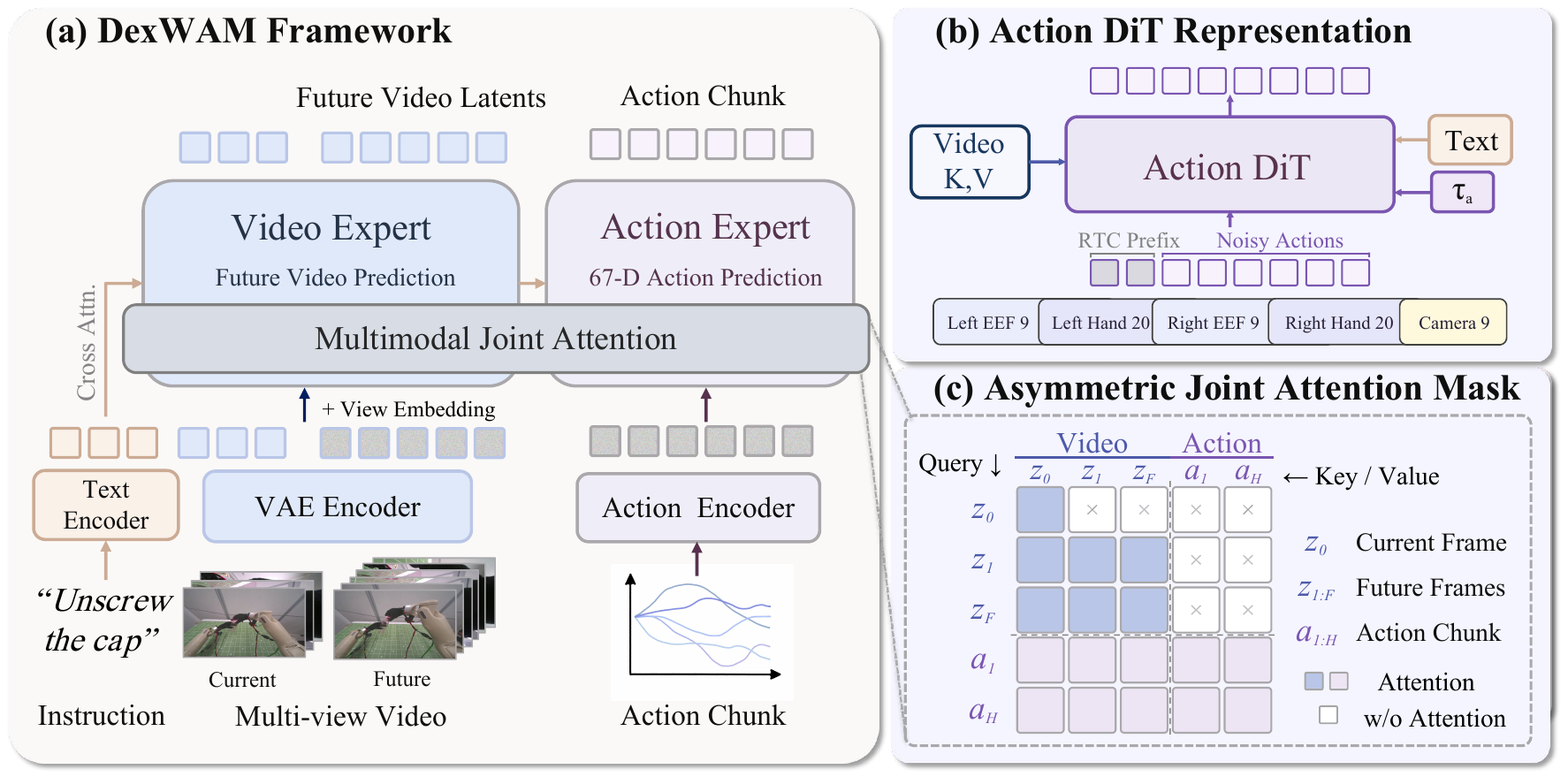}
    \vspace{-0.2cm}
    \caption{\textbf{Architecture of DexWAM.} (a) DexWAM jointly models future video latents and dexterous actions using a Video DiT and an Action DiT. Multi-view observations are encoded with view embeddings, while language instructions provide task conditioning. (b) The Action DiT predicts action velocities in a unified 67-D action space, including the poses of both wrists, finger joint angles, and camera motion. It also incorporates RTC prefixes for smooth execution. (c) The asymmetric attention mask allows action tokens to attend to future video latents, enabling visual predictions to guide action generation. }
    \label{fig:framework}
\end{figure*}

\subsection{Model Architecture} \label{sec:model}
As illustrated in Fig.~\ref{fig:framework} (a), DexWAM adopts a Mixture-of-Transformers (MoT)~\cite{liang2025mixtureoftransformers} architecture that combines a pretrained Wan2.2-5B video backbone~\cite{wan2025} with a lightweight diffusion transformer (DiT)~\cite{peebles2023scalable} for action prediction. The DiT matches the video backbone in the number of layers but employs a smaller hidden size for faster inference speed. The pre-trained T5 text encoder~\cite{raffel2020exploring} provides instruction features for cross-attention conditioning, while the video VAE compresses observations into latent video tokens. Noisy action chunks are linearly projected into action tokens. We further add learnable view embeddings to the video tokens to support both single-view and multi-view observations.

The joint attention mask is asymmetric as shown in Fig. \ref{fig:framework} (c). Noisy future video tokens attend to all video tokens. Action tokens attend bidirectionally within the action sequence and can access both clean first-frame and noisy future video tokens.

\subsection{Training Recipe} \label{sec:training}

We adopt a three-stage training recipe to learn generalizable dexterous manipulation skills from both human videos and real robot data: pre-training the video backbone on large-scale egocentric human videos; jointly training the video and action experts on human data; and fine-tuning the full model on a small amount of robot data for rapid adaptation to target tasks.

\subsubsection{Human Video-only Pre-training}
  We first adapt the the video backbone to embodied visual experience from our curated egocentric human video. Conditioned on the initial observation and language instruction, the model learns to predict future video latents through a flow-matching objective. Let $z$ denote the clean future video latents. Given Gaussian noise $\epsilon_v \sim \mathcal{N}(0,I)$ and timestep $\tau_v \in [0,1]$, we construct the noisy input and target velocity as
\begin{equation}
    z_{\tau_v} = (1-\tau_v)z + \tau_v\epsilon_v,
    \qquad
    u_v = \epsilon_v - z.
\end{equation}
The video backbone predicts the conditional velocity field
$v_{\theta}^{\mathrm{vid}}(z_{\tau_v},\tau_v,c)$, where $c$ contains the initial observation and language instruction. The training objective is
\begin{equation}
\label{eq:video_flow_matching}
    \mathcal{L}_{\mathrm{vid}}
    =
    \mathbb{E}_{z,\epsilon_v,\tau_v}
    \left[
        \left\|
            v_{\theta}^{\mathrm{vid}}(z_{\tau_v},\tau_v,c) - u_v
        \right\|_2^2
    \right].
\end{equation}
This stage encourages the backbone to capture hand–object interactions and manipulation dynamics without action supervision, providing an initialization for joint training.

\begin{figure*}[t]
    \centering
    \includegraphics[width=\textwidth]{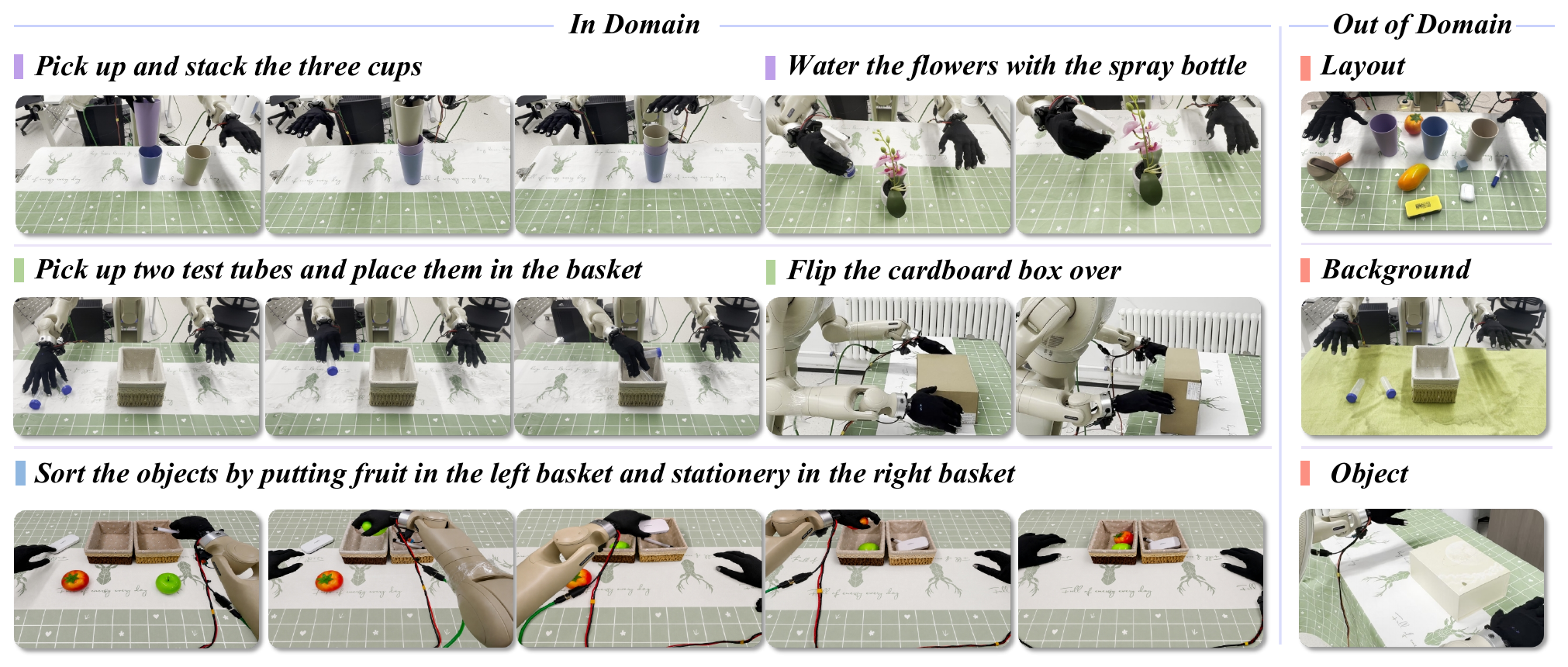}
    \vspace{-0.6cm}
    \caption{\textbf{Illustration of the five real-world manipulation tasks and OOD evaluation settings.} Representative stages are shown for each task. OOD conditions for selected tasks include variations in object identity, spatial layout, and background appearance to evaluate policy generalization beyond the training conditions.}
    
    \label{fig:task}
\end{figure*}

\subsubsection{Joint Video-Action Pre-training}
We then jointly train the video backbone and action expert on human video–action pairs. To align the action space with visual observations, we express wrist-arm actions as camera-frame delta pose, decoupling wrist motion from camera movement. Specifically, let $\mathcal{F}_{w}$ denote the world frame and $\mathcal{F}_{c}^{t}$ the camera frame at the current observation time $t$. We transform the current and future wrist positions $\mathbf{p}^{w}_{s}=(x_s,y_s,z_s)^\top$ and rotation matrices $\mathbf{R}^{w}_{s}$ from the world frame into the current camera frame $\mathcal{F}_{c}^{t}$:
\begin{equation}
\begin{aligned}
    \mathbf{p}^{c,t}_{s}
   &= \mathbf{R}^{cw}_{t}\mathbf{p}^{w}_{s}
       + \mathbf{t}^{cw}_{t}, \\
    \mathbf{R}^{c,t}_{s}
    &= \mathbf{R}^{cw}_{t}\mathbf{R}^{w}_{s},
    \quad s=t,\ldots,t+H,
\end{aligned}
\end{equation}
where $(\mathbf{R}^{c w}_{t}, \mathbf{t}^{c w}_{t})$ denotes the transformation from $\mathcal{F}_{w}$ to $\mathcal{F}_{c}^{t}$, and $H$ is the horizon of predicted action chunk. We then express future wrist poses as deltas relative to the current wrist pose in $\mathcal{F}_{c}^{t}$:
\begin{equation}
\begin{aligned}
    \Delta\mathbf{p}_{t,k}
    &= \mathbf{p}^{c,t}_{t+k}
       - \mathbf{p}^{c,t}_{t}, \\
    \Delta\mathbf{R}_{t,k}
    &= \mathbf{R}^{c,t}_{t+k}
       \left(\mathbf{R}^{c,t}_{t}\right)^{\top},
    \quad k=1,\ldots,H.
\end{aligned}
\end{equation}
We encode the relative rotation as a 6D vector $\Delta\mathbf{r}_{t,k}=\operatorname{rot6d}(\Delta\mathbf{R}_{t,k})$ and combine it with the position changes $\Delta\mathbf{p}_{t,k}$ to form a 9-dimensional wrist action. 

For finger-level control, retargeting the 20 non-wrist human hand keypoints yields absolute finger joint angles $\mathbf{q}_{s}\in\mathbb{R}^{20}$, expressed in radians. We combine these joint angles with relative wrist motion to form the bimanual action:
\begin{equation}
\begin{aligned}
    \mathbf{a}^{\mathrm{hand}}_{t,k}
    = \big[
        \Delta\mathbf{p}^{L}_{t,k},
        \Delta\mathbf{r}^{L}_{t,k},
        \mathbf{q}^{L}_{t+k}, 
        \Delta\mathbf{p}^{R}_{t,k},
        \Delta\mathbf{r}^{R}_{t,k},
        \mathbf{q}^{R}_{t+k}
    \big]
\end{aligned}
\end{equation}

Since egocentric trajectories also capture task-driven viewpoint adjustments, such as searching for objects and resolving occlusions. To align the action representation with these visual changes, we include head motion by appending camera extrinsic increments $\Delta\mathbf{c}_{t,k}$ to the bimanual action:
\begin{equation}
    \mathbf{a}_{t,k}
    =
    \left[
        \mathbf{a}^{\mathrm{hand}}_{t,k},
        \Delta\mathbf{c}_{t,k}
    \right].
\end{equation}
For action prediction, we adopt a flow-matching objective with noisy action chunks $a_{\tau_a}=(1-\tau_a)a+\tau_a\epsilon_a$ and target velocities $u_a=\epsilon_a-a$, where $\epsilon_a\sim\mathcal{N}(0,I)$. The resulting action loss $\mathcal{L}_{\mathrm{act}}$ is combined with the video loss to form the joint objective:
\begin{equation}
    \mathcal{L}
    =
    \lambda_v\mathcal{L}_{\mathrm{vid}}
    +
    \lambda_a\mathcal{L}_{\mathrm{act}},
\end{equation}
where $\lambda_v$ and $\lambda_a$ balance video and action co-training.

\subsubsection{Post-Training on Target Robots}

With the pretrained video backbone and action expert, we further fine-tune the full model end-to-end on a small amount of robot data for rapid adaptation to dexterous manipulation tasks. To facilitate the transfer of manipulation priors learned from human videos, we introduce several strategies during robot-only post-training.

First, robot post-training introduces additional wrist-camera observations that are absent during human pre-training, resulting in a visual input mismatch. To accommodate these additional observations, we adopt a multi-view encoding strategy~\cite{wang2025vggt} that that independently encodes head and wrist views with learnable view embeddings. Unlike previous approaches~\cite{yuan2026fast,wang2026openwam} that concatenate views into a single image, our design preserves view-specific representations while integrating complementary visual information. Second, we randomly drop wrist-view inputs with a probability of 50\% to reduce the observation gap between human and robot data. This strategy mitigates overreliance on wrist-camera observations and facilitates the transfer of manipulation priors learned from human pre-training.

Additionally, to support smooth and real-time control despite the inference latency of large WAMs, we adopt training-time realtime chunking (RTC)~\cite{black2025training}, which conditions each action prediction on the previously committed action chunk to generate temporally consistent future actions. During training, we simulate inference delay by sampling $d\sim\mathcal{U}(0,d_{\max})$, where $d_{\max}$ denotes the maximum delay. The first $d$ actions are fixed to their previously committed values and excluded from the action loss $\mathcal{L}_{\mathrm{act}}$.

\begin{table*}[tbp]
\centering
\caption{\textbf{Performance comparison on five dexterous manipulation tasks.} All models are fine-tuned and evaluated on tasks involving contact-rich interactions, fine-grained control, multi-finger coordination, and long-horizon task execution. Benefiting from large-scale pretraining on egocentric human data, DexWAM consistently outperforms the strong baseline $\pi_{0.5}$ and OpenWAM-$\alpha$ across all evaluated tasks. The best and second-best performance are highlighted in \textbf{bold} and \underline{underlined}.}
\vspace{-5pt}
\label{tab:performance_comp}
\adjustbox{width=\linewidth}{
\begin{tabular}{l|cccccccccc}
\toprule
\multirow{3}{*}{Method}
& \multicolumn{4}{c}{Fine-grained Control}
& \multicolumn{2}{c}{Contact-rich}
& \multicolumn{2}{c}{Multi-finger Coordination}
& \multicolumn{2}{c}{Long-horizon} \\
\cmidrule(lr){2-5}
\cmidrule(lr){6-7}
\cmidrule(lr){8-9}
\cmidrule(lr){10-11}
& \multicolumn{2}{c}{Stack the Cups}
& \multicolumn{2}{c}{Spray the Flower}
& \multicolumn{2}{c}{Flip the Box}
& \multicolumn{2}{c}{Grasp Test Tubes}
& \multicolumn{2}{c}{Sort Objects by Category} \\
\cmidrule(lr){2-3}
\cmidrule(lr){4-5}
\cmidrule(lr){6-7}
\cmidrule(lr){8-9}
\cmidrule(lr){10-11}
& SR$\uparrow$ & PSR$\uparrow$
& SR$\uparrow$ & PSR$\uparrow$
& SR$\uparrow$ & PSR$\uparrow$
& ~~SR$\uparrow$ & ~~PSR$\uparrow$
& ~~SR$\uparrow$ & ~~PSR$\uparrow$ \\
\midrule
$\pi_{0.5}$~\cite{intelligence2025pi_}
& 10\% & 0.150
& 10\% & 0.250
& 5\%  & 0.075
& 20\% & 0.467
& 0\%  & 0.250 \\
OpenWAM-$\alpha$~\cite{wang2026openwam}
& 15\% & 0.200
& 15\% & 0.325
& 5\%  & 0.100
& \underline{40\%} & 0.600
& \underline{40\%} & \underline{0.600} \\
Ours w/o pretrain
& \underline{50\%} & \underline{0.675}
& 15\% & 0.350
& 5\%  & 0.075
& 10\% & 0.367
& 0\%  & 0.200 \\
Ours (50\% pretrain data)
& \textbf{100\%} & \textbf{1.00}
& \underline{75\%} & \underline{0.825}
& \underline{30\%} & \underline{0.600}
& \underline{40\%} & \underline{0.617}
& 35\% & 0.550 \\
\rowcolor{blue!8}
Ours (Full pretrain data)
& \textbf{100\%} & \textbf{1.00}
& \textbf{90\%} & \textbf{0.925}
& \textbf{45\%} & \textbf{0.700}
& \textbf{70\%} & \textbf{0.850}
& \textbf{65\%} & \textbf{0.875} \\
\bottomrule
\end{tabular}}

\end{table*}

\section{Implementation Details}
We use pretrained Wan2.2-5B~\cite{wan2025} as the video backbone and set the hidden dimension of the action expert to 1024. We sample 13 video frames with a temporal stride of 4 and use an action horizon of $H=24$. Across all training settings, we use the AdamW~\cite{loshchilov2017decoupled} optimizer with a learning rate of $2 \times 10^{-5}$. We set the video and action loss weights to $\lambda_v=\lambda_a=1$. At inference time, we jointly denoise future video latents and action chunks over 10 steps.

\section{Experiments} \label{sec:exp}

We evaluate DexWAM along three axes, focusing on (1) \textbf{performance}, measured by success rates and progress scores on diverse bimanual dexterous manipulation tasks, (2) \textbf{generalization}, assessed through robustness to out-of-distribution shifts and transfer across scenes, and (3) \textbf{ablation studies}, examining the contributions of model design and post-training strategies.

\subsection{Experimental Setup}
We conduct experiments on the Tianji Gento Luna dual-arm system platform equipped with two 20-DoF Wuji2 dexterous hands. Across all configurations, the policy receives only RGB observations from one head-mounted camera and two wrist-mounted cameras. We evaluate four categories of dexterous manipulation tasks, \textit{Contact-rich}, \textit{Multi-finger Coordinated}, \textit{Fine-grained}, and \textit{Long-horizon} manipulation, covering diverse contact dynamics and temporal horizons. Representative tasks are shown in Figure \ref{fig:task}. For each task, we collect 150 teleoperated trajectories to fine-tune. 

Within each evaluation setting, all methods are evaluated using the same initial configurations. We report success rates computed over 20 rollouts per task. We also report normalized progress scores to quantify subtask completion.

\subsection{Evaluation Results in Real World}

\paragraph{Real-World Task Performance} We compare DexWAM with the vision-language-action (VLA) model $\pi_{0.5}$~\cite{intelligence2025pi_} and the world action model (WAM) OpenWAM-$\alpha$~\cite{wang2026openwam}, using identical target-task robot data for fine-tuning. As shown in Table~\ref{tab:performance_comp}, DexWAM consistently outperforms both baselines across all five tasks, demonstrating the effectiveness of large-scale egocentric human pretraining for dexterous manipulation. DexWAM achieves particularly strong performance in fine-grained control and contact-rich manipulation, while maintaining substantial advantages in more challenging tasks involving multi-finger coordination and long-horizon execution. For instance, the task \textit{Sort Objects by Category} requires coordinated bimanual manipulation and precise placement of objects into category-specific bins, where errors can easily accumulate over time. In this setting, DexWAM achieves the highest success rate and progress score, while baselines fail to complete most subtasks. These findings suggest that large-scale egocentric human pretraining supports the model’s ability to predict consistent actions, and recover from intermediate failures in extended sequences.

\begin{figure}[h]
    \centering
    \includegraphics[width=\linewidth]{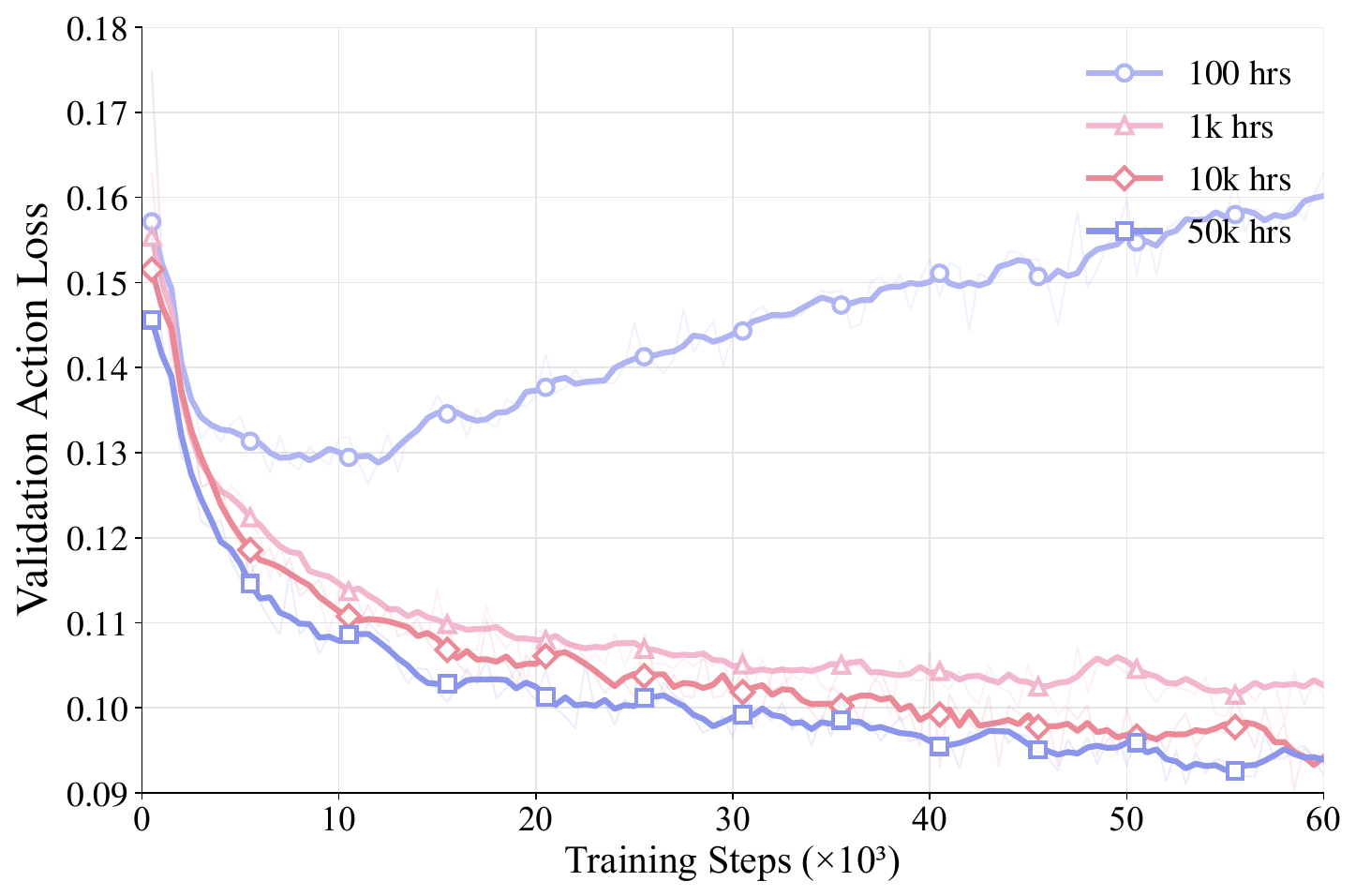}
    \vspace{-0.3cm}
    \caption{\textbf{Scaling behavior of human pre-training.} Validation action loss versus training steps for models pretrained on 100, 1k, 10k and 50k hours of human data. Performance improves steadily with continued training on larger datasets, whereas smaller datasets begin to overfit early.}
    \label{fig:validation_loss}
    \vspace{-0.5cm}
\end{figure}

\paragraph{Scaling Human Pre-training} We further investigate how scaling egocentric human pre-training data affects zero-shot offline evaluation and downstream real-robot performance. We pretrain models using 100, 1k, 10k, 50k hours of human data. As shown in Fig.~\ref{fig:validation_loss}, increasing the data scale consistently reduces the action prediction loss on the held-out validation set, while smaller datasets exhibit early overfitting. To further validate the transfer of open-loop improvements to real-world manipulation, we post-train models pretrained on pretrained on 0\%, 50\%, and 100\% of the human data. As shown in Table \ref{tab:performance_comp}, without egocentric pre-training, direct robot-only fine-tuning yields limited performance despite initialization from a large pretrained video backbone~\cite{wan2025}. In contrast, increasing the human pre-training data scale from 50\% to 100\% further improves downstream success rates. These results indicate that large-scale human data provides increasingly strong priors for manipulation.

\paragraph{Data Efficiency in Post-training} 
To evaluate whether egocentric human pretraining enables few-shot robot adaptation, we post-train models with and without human pretraining on 50, 100, and 150 robot demonstrations. As shown in Table~\ref{tab:robot_data_efficiency}, human pretraining consistently improves success rates across all three tasks and demonstration counts, with substantial gains even under limited robot supervision. Notably, with only 50 demonstrations, the human-pretrained model outperforms its counterpart trained on 150 demonstrations without human pretraining across all three tasks, demonstrating effective few-shot transfer of human manipulation priors to robot control. Increasing the number of robot demonstrations further boosts the pretrained model’s success rates, indicating that both human pretraining and robot supervision contribute to stronger performance. These results highlight the effectiveness of egocentric human pretraining in enabling data-efficient adaptation while supporting further gains from additional robot demonstrations.

\begin{table}[h]
    \centering
    \caption{\textbf{Robot data efficiency on representative tasks.}
    We report task success rates for models with and without egocentric human pretraining, each post-trained on 50, 100, or 150 robot demonstrations. Human-pretrained models outperform their counterparts even when post-trained on fewer robot demonstrations.}
    \label{tab:robot_data_efficiency}
    \adjustbox{width=\linewidth}{
    \begin{tabular}{l|ccccc>{\columncolor{blue!8}}c}
        \toprule
        \multirow{3}{*}{Tasks}
        & \multicolumn{6}{c}{The Number of Robot Demonstrations} \\
        \cmidrule(lr){2-7}
        & \multicolumn{2}{c}{50}
        & \multicolumn{2}{c}{100}
        & \multicolumn{2}{c}{150} \\
        \cmidrule(lr){2-3}
        \cmidrule(lr){4-5}
        \cmidrule(lr){6-7}
        & ~~w/o~~ & ~~w/~~ & ~~w/o~~ & ~~w/~~ & ~~w/o~~ & ~~w/~~ \\
        \midrule
   Stacking
    & 30\% & 80\% & 45\% & 80\% & 50\% & \textbf{100\%} \\
    Spraying
    & 10\% & 50\% & 15\% & 60\% & 15\% & \textbf{90\%} \\
    Grasping
    & 5\% & 30\% & 10\% & 40\% & 10\% & \textbf{70\%} \\
            \bottomrule
    \end{tabular}
    }
\end{table}

\subsection{Generalization}

To assess policy generalization under visual distribution shifts, we evaluate the flipping task with novel objects, the grasping task against unseen backgrounds, and the stacking task with out-of-distribution (OOD) spatial layouts, as illustrated in Figure~\ref{fig:task}. As summarized in Table~\ref{tab:generalization}, large-scale egocentric human pretraining improves average performance on both evaluation metrics. DexWAM achieves the highest success rates across all three OOD settings, although completing the flipping task with objects of different sizes remains challenging. Moreover, the full-data model achieves a higher average OOD success rate than the 50\% variant, demonstrating further gains in generalization as the pretraining data scale increases. These findings suggest that scaling egocentric human pre-training strengthens robustness to visual distractors and supports skill transfer to unseen environments.

\begin{table}[htp]
    \centering
    \caption{\textbf{Generalization performance under various visual perturbations.} DexWAM achieves the best performance across all three OOD settings. Scaling egocentric pretraining data consistently improves robustness to visual changes. The best and second-best performance are highlighted in \textbf{bold} and \underline{underlined}. }
    \vspace{-2pt}
    \label{tab:generalization}
    \adjustbox{width=\linewidth}{
\begin{tabular}{l|cccccc}
    \toprule
    \multirow{3}{*}{Method}
    & \multicolumn{2}{c}{Stacking}
    & \multicolumn{2}{c}{Flipping}
    & \multicolumn{2}{c}{Grasping}
  \\
    \cmidrule(lr){2-3}
    \cmidrule(lr){4-5}
    \cmidrule(lr){6-7}
 
    & \multicolumn{2}{c}{Lay. OOD}
    & \multicolumn{2}{c}{Obj. OOD}
    & \multicolumn{2}{c}{Bg. OOD} 
  \\
    \cmidrule(lr){2-3}
    \cmidrule(lr){4-5}
    \cmidrule(lr){6-7}
    
    & SR$\uparrow$ & PSR$\uparrow$
    & SR$\uparrow$ & PSR$\uparrow$
    & SR$\uparrow$ & PSR$\uparrow$
   \\
    \midrule
    $\pi_{0.5}$~\cite{intelligence2025pi_}
& 5\% & 0.125
& 0\% & 0.025
& 10\% & 0.367
\\

OpenWAM-$\alpha$~\cite{wang2026openwam}
& 5\% & 0.100
& 0\% & 0.050
& 30\% & 0.517
 \\

Ours w/o pretrain
& 30\% & 0.450
& 0\% & 0.025
& 10\% & 0.400
 \\

Ours (50\% pretrain data)
& \underline{80\%} &  \underline{0.875}
& \underline{10\%} & \underline{0.425}
& \underline{35\%} & \underline{0.583}
 \\

\rowcolor{blue!8}
Ours (Full pretrain data)
& \textbf{100\%} & \textbf{1.00}
& \textbf{20\%} & \textbf{0.55}
& \textbf{40\%} & \textbf{0.617}
 \\
    \bottomrule
\end{tabular}
}
\end{table}

\begin{figure*}[t]
    \centering
    \includegraphics[width=\textwidth]{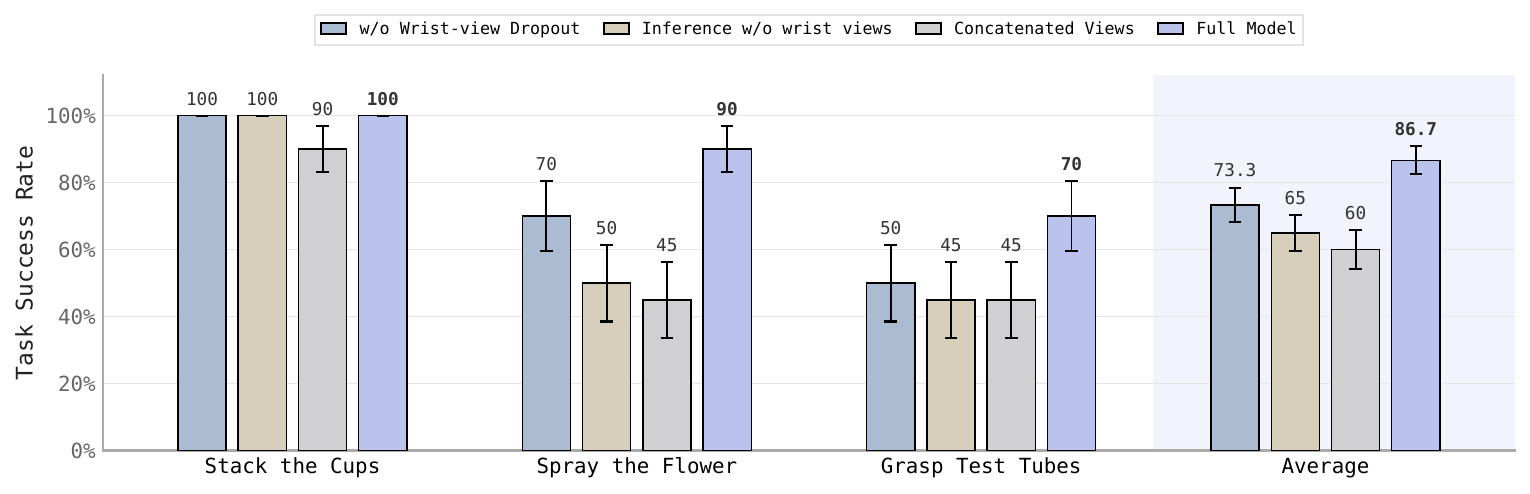}
    \vspace{-0.5cm}
    \caption{\textbf{Performance comparison on different multi-view training strategies.} We compare single-image concatenation, separate view encoding with and without wrist-view dropout, and inference without wrist-view observations. The complete multi-view design consistently performs best by reducing differences between human and robot views while using additional information from wrist cameras. }
    \label{fig:multi_view_ablation}
\end{figure*}

\subsection{Ablation Studies}
In this section, we examine the contributions of key policy components, including camera tokens for pre-training and adaptation strategies for post-training. We conduct ablations on representative tasks such as stacking, spraying, and grasping, which require precise spatial localization and coordinated multi-finger control.

\subsubsection{Effectiveness of Camera Tokens in Pretraining}
We investigate the effect of incorporating camera extrinsic tokens into the action representation during pretraining. Both variants are pretrained on the same 10K hours of egocentric human data under identical training and evaluation settings. As shown in Table~\ref{tab:camera_token_ablation}, incorporating camera tokens improves both success rates and progress scores across the evaluated tasks. These improvements suggest that camera tokens provide explicit supervision for egocentric viewpoint changes, allowing the model to distinguish camera motion from hand-object interaction dynamics. This mitigates the impact of human camera motion on action representations and promotes the transfer of learned manipulation skills to robot control.

\begin{table}[htp]
    \centering
    \caption{\textbf{Ablation on camera extrinsic tokens in pretraining.} Both variants are pretrained on the same dataset under identical training and evaluation configurations. Incorporating camera tokens improves downstream performance by distinguishing camera motion from hand-object interaction dynamics.}
    \label{tab:camera_token_ablation}
   \adjustbox{width=\linewidth}{
\begin{tabular}{l|cccccc}
    \toprule
    \multirow{2}{*}{Setting}
        & \multicolumn{2}{c}{Stacking}
        & \multicolumn{2}{c}{Spraying}
        & \multicolumn{2}{c}{Grasping} \\
    \cmidrule(lr){2-3}
    \cmidrule(lr){4-5}
    \cmidrule(lr){6-7}
        & SR$\uparrow$ & PSR$\uparrow$
        & SR$\uparrow$ & PSR$\uparrow$
        & SR$\uparrow$ & PSR$\uparrow$ \\
    \midrule
   w/o Camera Tokens
    & 95\% & 0.975
    & 35\% & 0.575
    & \textbf{30\%} & 0.550 \\
\rowcolor{blue!8}
\textbf{w/ Camera Tokens}
    & \textbf{100\%} & \textbf{1.000}
    & \textbf{60\%} & \textbf{0.750}
    & \textbf{30\%} & \textbf{0.600} \\
    \bottomrule
\end{tabular}
}
\end{table}

\subsubsection{Effect of Multi-view Design}

Robot post-training introduces wrist views absent from human pre-training. We compare separate view encoding with single-image concatenation~\cite{yuan2026fast}, which combines head and wrist views into one image. As shown in Fig.~\ref{fig:multi_view_ablation}, concatenation yields the lowest average success rate of 60.0\%, whereas separate encoding without wrist-view dropout achieves 73.3\%. The lower performance of concatenation may stem from the visual distribution shift introduced by tiled images, whose spatial layout differs substantially from the single-view egocentric videos used during pre-training. In contrast, separate encoding preserves the spatial structure of each view.

Adding 50\% wrist-view dropout further increases the average success rate to 86.7\%. These improvements suggest that dropout facilitates adaptation to the additional wrist views and helps bridge the visual gap between human and robot data. Removing wrist-view inputs at inference reduces the average success rate to 65.0\%, confirming that the policy relies on wrist-camera information despite dropout during training. These results show that our design of combining separate view encoding with wrist-view dropout enhances multi-view adaptation while retaining the benefits of wrist-camera observations.



\section{Conclusion}
In this work, we present DexWAM, a general world action model for dexterous manipulation that leverages large-scale egocentric human experience. By combining carefully processed human demonstrations with robot-domain post-training, DexWAM transfers broad manipulation knowledge to real dexterous robots while addressing embodiment and observation differences between human and robot data. Experiments on real robots show that DexWAM consistently outperforms strong VLA and WAM baselines and exhibits robust generalization to unseen scenes and objects. These results highlight the potential of egocentric human experience as a scalable source of prior knowledge for general-purpose dexterous robot learning.



{
    \small
    \bibliographystyle{ieeenat_fullname}
    \bibliography{main}
}

\clearpage
\maketitlesupplementary

\appendix
\begin{figure}[t]
    \centering
    \includegraphics[width=\linewidth]{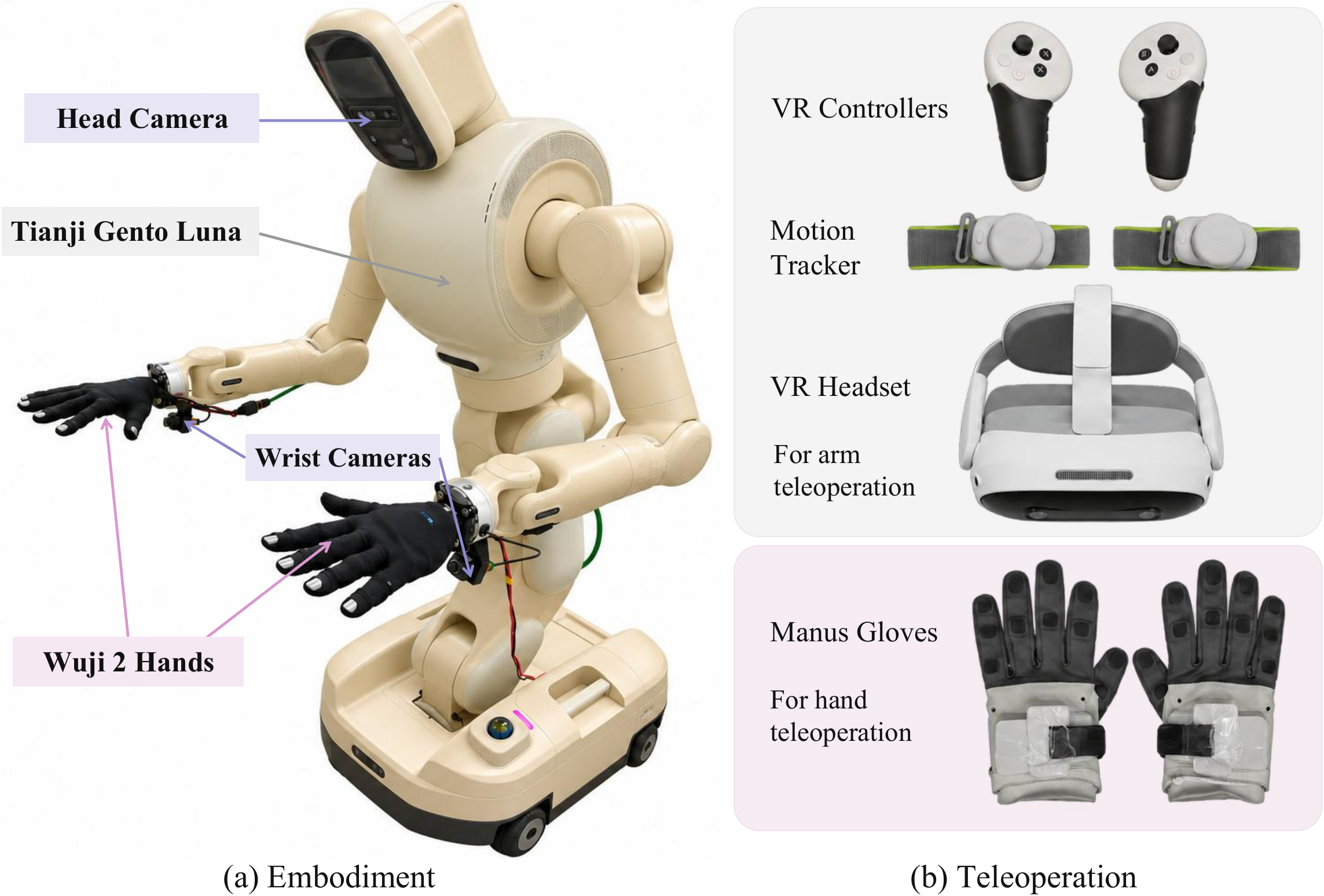}
    \caption{\textbf{Embodiment and teleoperation setup.} (a) The bimanual Tianji Gento Luna robot equipped with Wuji 2 hands, a head camera, and two wrist cameras. (b) The teleoperation setup uses a PICO VR headset, controllers, and motion trackers for arm control, and Manus gloves for hand control.}
    \label{fig:hardware}
\end{figure}

\section{Robot Platform and Data Collection}
We deploy our model on a bimanual Tianji Gento Luna robot equipped with two Wuji2 dexterous hands, as shown in Fig.~\ref{fig:hardware}. A head-mounted camera and two wrist-mounted cameras provide complementary views of hand-object interactions. We collect robot demonstrations through a teleoperation system that combines PICO devices for arm control with MANUS gloves for finger tracking. The teleoperator's arm movements are mapped to robot end-effector poses. At the same time, the motions of the thumb, index, and middle fingers captured by the gloves are retargeted to the Wuji2 hands for dexterous control. During data collection, we record synchronized multi-view images and robot actions for post-training.

\section{Additional Ablation Studies}

\subsection{Progressive Training Strategy}
\begin{figure*}[t]
    \centering
    \includegraphics[width=0.95\linewidth]{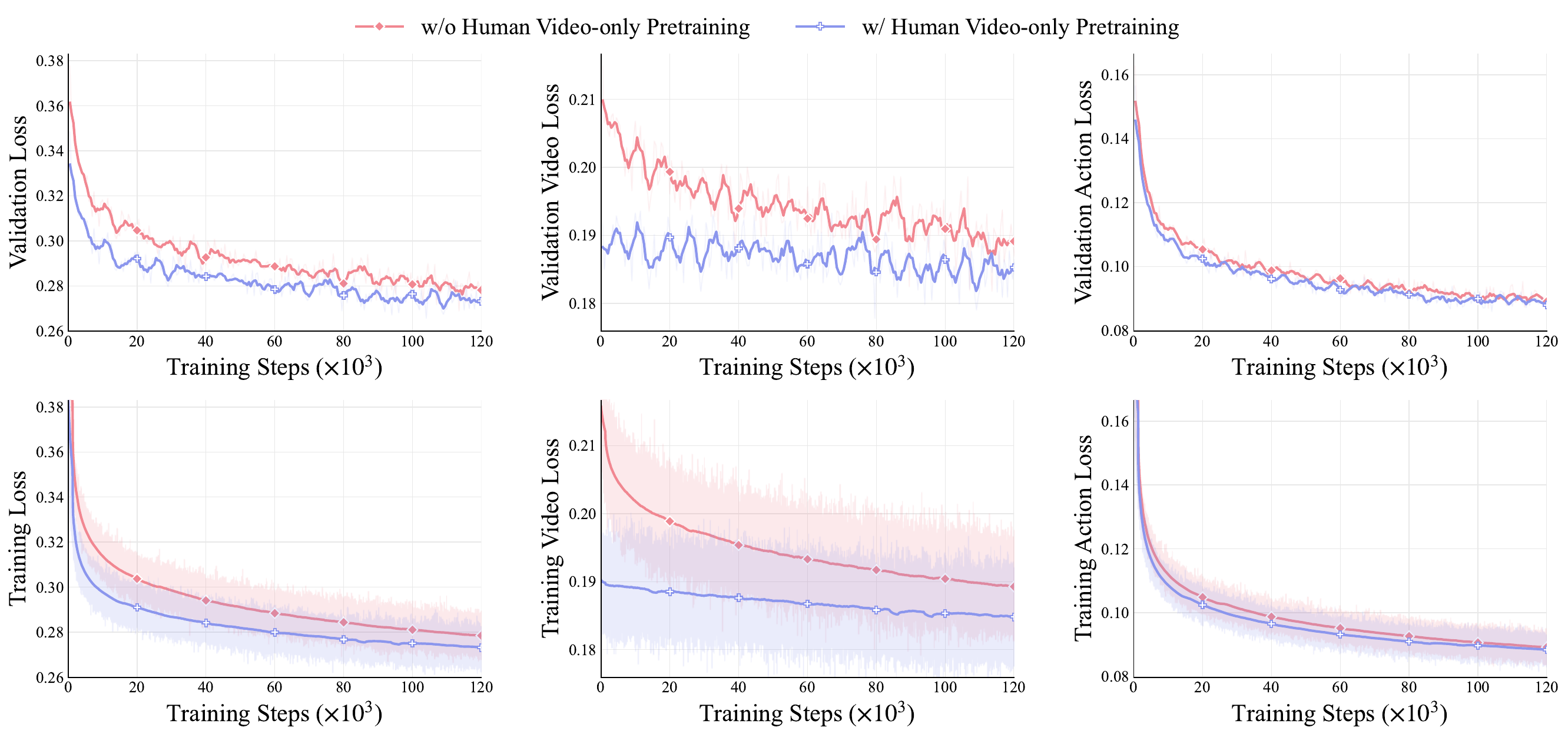}
    \vspace{-0.2cm}
   \caption{\textbf{Training curves with and without human video-only pretraining.} We report validation losses and training losses for the joint objective, video prediction, and action prediction. An additional human video-only pretraining stage improves convergence and reduces action prediction loss.}
    \label{fig:progressive_training}
\end{figure*}

To evaluate the contribution of human video-only pretraining to policy learning efficiency, we compare joint video-action pretraining with and without this initial stage. Both variants use the full human dataset and are evaluated through open-loop action prediction on a held-out validation set during joint training. As shown in Fig.~\ref{fig:progressive_training}, initialization from human video-only pretraining leads to faster convergence and lower validation loss during joint video-action pretraining. These results suggest that prior adaptation to egocentric visual dynamics provides a useful initialization for subsequent action learning, supporting the effectiveness of our progressive training strategy.

\subsection{Effect of Training-Time RTC}
We compare synchronous execution, inference-time RTC, and training-time RTC on the \textit{Spray the Flower} task. All variants are evaluated on a single NVIDIA GeForce RTX 5090 GPU with 10 denoising steps and an action chunk length of 24. We measure the average execution time per action chunk over 10 consecutive chunks during closed-loop execution, including inference, communication, action execution, and delays. Task performance is evaluated in terms of success rate and progress score. As shown in Table~\ref{tab:rtc_efficiency}, both RTC variants reduce the average execution time per chunk compared with synchronous execution. Training-time RTC achieves the lowest execution time while also attaining the highest task success rate.

\begin{table}[h]
    \centering
    \caption{\textbf{Comparison of RTC strategies on the \textit{Spray the Flower} task.} We report the average execution time per action chunk, task success rate, and progress score. All variants are evaluated on a single NVIDIA GeForce RTX 5090 GPU under identical inference settings.}
    \label{tab:rtc_efficiency}
  \adjustbox{width=\linewidth}{

    \begin{tabular}{lccc}
        \toprule
        Method
        & Time (s) $\downarrow$
        & Success Rate $\uparrow$ & Progress Score$\uparrow$ \\
        \midrule
        Synchronous & 7.00 & 65\%  & 0.800 \\
        Inference-time RTC    & 3.17 & 75\% & 0.850 \\
        \rowcolor{blue!8}
        Training-time RTC     & \textbf{2.92} & \textbf{90\%} & \textbf{0.925}\\
        \bottomrule
    \end{tabular}}
\end{table}

\subsection{Camera Token Ablation}
\begin{figure}[h]
    \centering
    \includegraphics[width=0.95\linewidth]{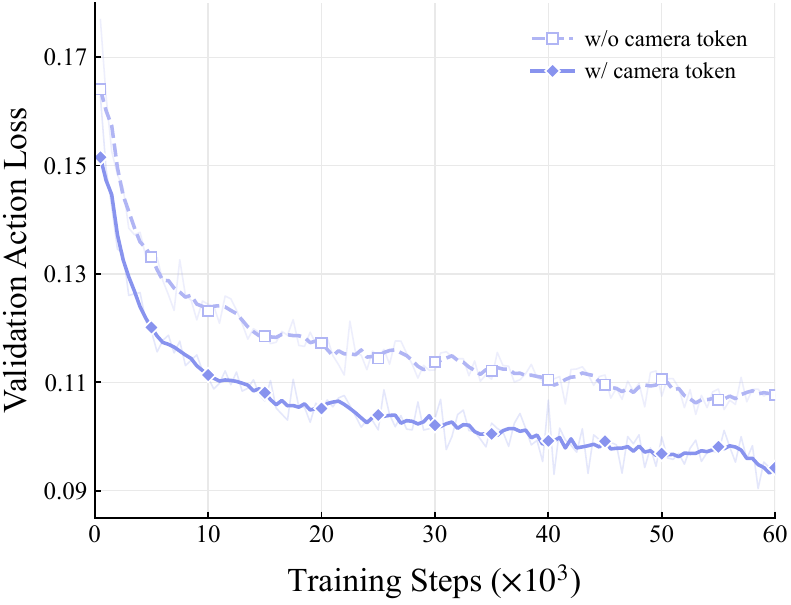}
    \vspace{-0.3cm}
    \caption{\textbf{Pretraining curves with and without camera tokens.} Including camera tokens consistently reduces validation action loss throughout pretraining by aligning the action representation with the observed visual changes.}
    \label{fig:camera_token_ablation}
\end{figure}

To complement the analysis in the main paper, Fig.~\ref{fig:camera_token_ablation} compares the validation action prediction loss throughout pretraining with and without camera tokens. The model with camera tokens converges faster and reaches a lower validation loss. In egocentric videos, head motion can shift the apparent positions of hands and objects even when they remain stationary in the world frame. Explicitly representing camera motion in the action space helps the model distinguish these viewpoint changes from visual changes caused by hand–object interactions. The lower validation loss suggests that this distinction helps the model learn a more consistent correspondence between manipulation actions and their visual effects.

\section{Limitation and Future Work}
Although our results demonstrate the effectiveness of egocentric pre-training, the current model and data scales remain limited. The lack of tactile feedback in the data and robot embodiments also constrains contact-rich manipulation performance. Future work will scale both the model and data to capture broader priors, and incorporate tactile sensing to further improve generalization and dexterity.


\section{Training Details}
\label{sec:training_details}

DexWAM follows a three-stage training procedure comprising video-only pretraining, joint video-action pretraining, and task-specific robot post-training. The model architecture and training configurations are detailed below.

\subsection{Pretraining}
DexWAM consists of a video expert initialized from Wan2.2-TI2V-5B and a lightweight action expert, with architectural details summarized in Table~\ref{tab:model_architecture}. We first train the video expert on egocentric human videos, followed by joint video-action pretraining. The text encoder and VAE remain frozen throughout both stages. Table~\ref{tab:pretraining_config} summarizes the optimization settings and input configurations.

\begin{table}[htp]
    \centering
    \small
    \caption{\textbf{Model architecture of DexWAM.}}
    \label{tab:model_architecture}
    \adjustbox{width=\linewidth}{
    \begin{tabular}{lcc}
        \toprule
        Configuration & ~~~~Video Expert~~~~ & ~~~~Action Expert~~~~\\
        \midrule
        Parameters & 5.00B & 1.02B \\
        Transformer layers & 30 & 30 \\
        Hidden dimension & 3,072 & 1,024 \\
        Feed-forward dimension & 14,336 & 4,096 \\
        Attention heads & 24 & 24 \\
        Head dimension & 128 & 128 \\
        \bottomrule
    \end{tabular}
    }
\end{table}

\begin{table}[h]
    \centering
    \small
    \caption{\textbf{Training configurations of Stage 1 and Stage 2.}}
    \label{tab:pretraining_config}
    \adjustbox{width=\linewidth}{
    \begin{tabular}{lc}
        \toprule
        Setting ~~~~~~~~~~~~~ & ~~~~~~~~~~~~~~~~~~~~~~~~~~~~~Value~~~~~~~~~~~~~~~~~~~~~~~~~~~~~ \\
        \midrule
        Training steps & 120,000 \\
        Global batch size & 512 \\
        Optimizer & AdamW \\
        Learning rate & $2 \times 10^{-5}$ \\
        LR schedule & Linear \\
        Weight decay & 0.01 \\
        AdamW $(\beta_1,\beta_2)$ & $(0.9,0.95)$ \\
        Gradient clipping norm & 1.0 \\
        EMA target decay & 0.9999 \\
        Distributed training & DDP \\
        \midrule
        Video frames & 13 \\
        Video stride & 4 \\
        Image resolution & $384 \times 480$ \\
        Action horizon & 24 \\
        Video flow shift & 6.0 \\
        Action flow shift & 1.0 \\
        Loss weights $(\lambda_v,\lambda_a)$ & $(1,1)$ \\
        \bottomrule
    \end{tabular}
    }
\end{table}

\subsection{Post-training}
\label{sec:posttraining_configuration}

\paragraph{Baselines}
We fine-tune $\pi_{0.5}$ and OpenWAM-$\alpha$ on the same target-task robot demonstrations used for DexWAM. Each baseline is initialized from its pretrained checkpoint and fine-tuned independently for each task. For \(\pi_{0.5}\), we predict 24-step action chunks of 54-dimensional absolute joint positions covering both arms and dexterous hands. We update all model parameters using its original action flow-matching objective, with proprioceptive conditioning and real-time chunking disabled. Training uses AdamW with a global batch size of 32, a peak learning rate of \(2\times10^{-5}\), a 1,000-step warmup, and cosine learning-rate decay.

For OpenWAM-\(\alpha\), we jointly fine-tune the video and action DiT using equally weighted flow-matching losses. The text encoder and VAE remain frozen. Robot end-effector and finger commands are converted to the model’s unified 80-dimensional action representation. Training uses AdamW with a global batch size of 32 and a peak learning rate of \(10^{-4}\). The learning rate increases during the first 5\% of training steps and then follows cosine decay.

\paragraph{Our DexWAM}
We fine-tune DexWAM independently for each task, initializing from the same pretrained video-action checkpoint. Both the video and action experts are updated, while the text encoder and VAE remain frozen. Table~\ref{tab:posttraining_config} summarizes the post-training configurations.

\begin{table}[h]
    \centering
    \small
    \caption{\textbf{Training configurations of Stage 3.}}
    \label{tab:posttraining_config}
    \adjustbox{width=\linewidth}{
    \begin{tabular}{lc}
        \toprule
        Setting ~~~~~~~~~~~~~ & ~~~~~~~~~~~~~~~~~~~~~~~~~~~~~Value~~~~~~~~~~~~~~~~~~~~~~~~~~~~~ \\
        \midrule
        Training steps & 10,000 \\
        Global batch size & 32 \\
        Optimizer & AdamW \\
        Learning rate & $2 \times 10^{-5}$ \\
        LR schedule & Cosine \\
        Weight decay & 0.01 \\
        AdamW $(\beta_1,\beta_2)$ & $(0.9,0.95)$ \\
        Gradient clipping norm & 1.0 \\
        EMA target decay & 0.9999 \\
        \midrule
        Video frames & 13 \\
        Video stride & 4 \\
        Head-camera resolution & $320 \times 576$ \\
        Wrist-camera resolution & $128 \times 224$ \\
        Joint wrist-view dropout & 0.5 \\
        Action horizon & 24 \\
        Video flow shift & 6.0 \\
        Action flow shift & 1.0 \\
        Loss weights $(\lambda_v,\lambda_a)$ & $(1,1)$ \\
        RTC clean prefix length & $\mathcal{U}(0,13)$ \\
        \bottomrule
    \end{tabular}
    }
\end{table}

\subsection{Training Infrastructure}
We use DistributedDataParallel (DDP) with BF16 mixed precision for multi-GPU training. To improve training efficiency, we employ FlashAttention, fused QKV projections, and \texttt{torch.compile} optimizations for RMSNorm, RoPE, and VAE encoding. We use fused AdamW for parameter updates and pinned memory with multi-worker prefetching for data loading. Exponential moving average (EMA) parameters are sharded across GPUs to reduce per-device memory usage.

\section{Real-World Evaluation Protocols}
This section details the real-world evaluation of Section \ref{sec:exp}. We describe the evaluation metrics and task-specific success criteria for five real-world manipulation tasks. We report two metrics: the normalized progress score (PSR) and the final success rate (SR).

\subsection{Final Success Rate}
We evaluate task completion using the percentage of trials in which the full task objective is achieved:
\begin{equation}
    S_{\mathrm{final}}
    = \frac{N_{\mathrm{success}}}{N_{\mathrm{trial}}} \times 100\%,
\end{equation}
where $N_{\mathrm{success}}$ counts fully completed trials and $N_{\mathrm{trial}}$ denotes the total number of valid trials.

\subsection{Progress Score}
The progress score quantifies partial task completion as the proportion of required manipulation steps completed, even when the full task objective is not achieved. Depending on the task, these steps correspond to individual object placements or predefined manipulation stages. For trial $i$, $n_i$ denotes the number of completed steps and $m_i$ denotes the total number of required steps. We compute the normalized progress score as
\begin{equation}
    S_{\mathrm{process}}
    = \frac{\sum_i n_i}{\sum_i m_i} .
\end{equation}

\subsection{Task-Specific Criteria}

\begin{itemize}
\item \textbf{Stack the Cups.}
Each trial involves three cups. Success requires all three cups to form a stable stack. Progress is evaluated in four stages: (i) picking up the first cup, (ii) stacking it on the base cup, (iii) picking up the second cup, and (iv) stacking it on top.

\item \textbf{Spray the Flower.}
Success requires picking up the spray bottle with the right hand and pressing the nozzle to spray water onto the flower. Progress is evaluated in two stages: (i) picking up the spray bottle and (ii) pressing the nozzle to spray the flower.

\item \textbf{Flip the Box.}
Success requires turning the box upright so that it stands stably on the table. Progress is evaluated in two stages: (i) contacting the box and starting the flip and (ii) completing the flip.

\item \textbf{Grasp Test Tubes.}
Each trial involves two test tubes. Success requires grasping both tubes with the correct fingers and placing them into the basket. Progress is evaluated in three stages: (i) grasping the first tube with the designated fingers, (ii) grasping the second tube with the designated fingers, and (iii) placing both tubes into the basket.

\item \textbf{Sort Objects by Category.}
Each trial involves four objects. Success requires placing all fruit items into the left basket and all stationery items into the right basket. Progress is evaluated in four stages, one for each object placed into the correct basket. Objects placed into the wrong basket do not count toward progress.
\end{itemize}

\section{More Implementation Details}

In this section, we provide additional implementation details of our data processing pipeline, covering video filtering, trajectory quality control, hand retargeting, and hierarchical language annotation.

\subsection{Trajectory Quality Pre-filering}
Original MediaPipe Hand keypoints and wrist poses are stored in the SLAM world frame, where the positive $Y$ axis points upward, and the $X$-$Z$ plane is horizontal. Camera coordinates follow the OpenCV convention, with the positive $X$, $Y$, and $Z$ axes pointing rightward, downward, and forward, respectively. The raw extrinsics transform world coordinates into camera coordinates as $\mathbf{p}_{c}=\mathbf{R}_{w2c}\mathbf{p}_{w}+\mathbf{t}_{w2c}$, and we store their inverse as the camera-to-world transformation.

We filter trajectories based on hand articulation plausibility, hand visibility, pose continuity, and camera motion. Hand and camera pose discontinuities are identified when frame-to-frame translation or rotation changes exceed both the respective absolute threshold of \(0.1\,\mathrm{m}\) or \(45^\circ\) and a MAD-based robust z-score of 8. We additionally discard episodes in which the right head-mounted camera deviates more than \(3\,\mathrm{m}\) from its initial position. To assess hand visibility, we transform both palm positions into the camera frame and project them onto the image plane:
\begin{equation}
    u = f_x X_c/Z_c + c_x,\qquad
    v = f_y Y_c/Z_c + c_y,
\end{equation}
where $(f_x,f_y)$ and $(c_x,c_y)$ denote the provided focal lengths and principal point, respectively. The pixel origin is the top-left corner, with $u$ increasing rightward and $v$ downward. Frames are marked as invalid when either palm falls outside the field of view. These checks are combined into frame-level validity masks, and episodes with a high proportion of invalid frames are discarded.

\subsection{Hand Retargeting and Post-Filtering}
We retarget the 21 keypoints of each human hand to the 20-DoF Wuji2 hand to obtain robot finger joint targets. We first center the hand keypoints at the wrist and transform them into a local wrist frame estimated from the hand landmarks. This removes the hand's global translation and rotation while preserving the relative positions of the fingers. We then apply a fixed rotation for each hand to align the local keypoints with the corresponding Wuji2 hand frame. Specifically, for each hand $h\in\{L,R\}$,
\begin{equation}
\mathbf{x}_{t,i}^{h}
=
\mathbf{C}_{h}
\left(\mathbf{B}_{t}^{h}\right)^{\top}
\left(\mathbf{p}_{t,i}^{h}-\mathbf{p}_{t,0}^{h}\right),
\quad i=0,\ldots,20,
\end{equation}
where $h\in\{L,R\}$ identifies the left or right hand, $\mathbf{x}_{t,i}^{h}$ denotes the aligned 3D position of the $i$-th keypoint at time $t$, $\mathbf{p}_{t,i}^{h}$ is its original position in the world frame, and $\mathbf{p}_{t,0}^{h}$ is the wrist position. $\mathbf{B}_{t}^{h}$ is the wrist-to-world rotation matrix estimated from the hand landmarks, and $\mathbf{C}_{h}$ is the fixed rotation that aligns the wrist-local keypoints with the corresponding Wuji2 hand frame.

Using the aligned keypoints, we optimize the Wuji2 joint angles to match the human finger configuration under kinematic and joint-limit constraints. The joint rotation axes and positive rotation directions are defined by the corresponding hand URDF. Wrist poses are retained separately in the SLAM world frame. The retargeting procedure is detailed below.

\paragraph{Retargeting Algorithm} 
The egocentric human data used for pretraining provide 21 3D keypoints for each hand. We convert these keypoints offline to the 20-DoF joint space of the Wuji2 hand. For each video timestamp $t$, we represent the 21 keypoints of each hand as $\mathbf{X}_t^h \in \mathbb{R}^{21\times3}$, where $h\in\{L,R\}$ identifies the left or right hand. We first transform the hand keypoints into a local wrist frame estimated from the wrist and the index- and middle-finger MCP landmarks. We then apply a fixed rotation calibration to align the local wrist frame with the corresponding target robot hand frame. The wrist pose is retained in the SLAM world frame, while inverse kinematics optimizes only the finger joint angles.

To accommodate morphological differences, we preserve the direction of each human finger segment and replace its length with that of the corresponding robot finger segment. For each finger $f$, the target landmarks are obtained sequentially from the finger base as follows:
\begin{equation}
    \hat{\mathbf{p}}_{t,f,k}
    =
    \hat{\mathbf{p}}_{t,f,k-1}
    + \ell_{f,k}^{r}\mathbf{d}_{t,f,k},
\end{equation}
where $\mathbf{d}_{t,f,k}$ denotes the unit direction of each human finger segment, and $\ell_{f,k}^{r}$ gives the length of the corresponding robot segment from the Wuji2 URDF. Starting from the robot finger base, we use these directions and lengths to compute each target position. Each segment is adjusted individually to match the robot hand’s dimensions.

We then recover the joint angles to match the target finger positions and fingertip directions while limiting changes between consecutive frames:
\begin{equation}
\begin{aligned}
\mathbf{q}_t^\star
= \arg\min_{\mathbf{q}\in\mathcal{Q}}\;
&\sum_{f\in\mathcal{F}}
\Big[
(1-\alpha_{t,f})
\mathcal{L}_{\mathrm{full},t}^{f}(\mathbf{q}) 
+\alpha_{t,f}
\mathcal{L}_{\mathrm{tip},t}^{f}(\mathbf{q})
\Big] \\
&+\lambda
\|\mathbf{q}-\mathbf{q}_{t-1}^{\star}\|_2^2,
\end{aligned}
\label{eq:retargeting}
\end{equation}
where $\mathbf{q}\in\mathbb{R}^{20}$ contains the robot hand's joint angles, $\mathcal{F}$ is the set of five fingers, and $\mathcal{Q}$ restricts each joint to the range specified in the URDF. The final term regularizes joint-angle changes between consecutive frames, with $\lambda$ controlling the regularization strength. 

The full-finger loss $\mathcal{L}_{\mathrm{full},t}^{f}$ minimizes the position errors between three robot landmark positions and their corresponding targets:
\begin{equation}
    \mathcal{L}_{\mathrm{full},t}^{f}(\mathbf{q})
    =
    \frac{1}{3}\sum_{j\in\mathcal{J}_f}
    \rho_\delta\!\left(
        \mathbf{p}_{f,j}^{r}(\mathbf{q})
        -\hat{\mathbf{p}}_{t,f,j}
    \right),
\end{equation}
where $\mathbf{p}_{f,j}^{r}(\mathbf{q})$ denotes the landmark position obtained through robot forward kinematics, $\hat{\mathbf{p}}_{t,f,j}$ is the corresponding target position, and $\rho_\delta$ is the Huber loss. All positions are defined relative to the robot palm. The set $\mathcal{J}_f$ includes the PIP, DIP, and fingertip landmarks for non-thumb fingers, and the MCP, IP, and fingertip landmarks for the thumb. 

The fingertip loss $\mathcal{L}_{\mathrm{tip},t}^{f}$ is used to reproduce pinching gestures by minimizing errors in fingertip positions and the directions of the final finger segments:
\begin{equation}
\begin{split}
    \mathcal{L}_{\mathrm{tip},t}^{f}(\mathbf{q})
    ={}&
    w_p\,\rho_\delta\!\left(
        \mathbf{p}_{f,\mathrm{tip}}^{r}(\mathbf{q})
        -\hat{\mathbf{p}}_{t,f,\mathrm{tip}}
    \right) \\
    &+w_d\,\rho_\delta\!\left(
        \mathbf{d}_{f,\mathrm{distal}}^{r}(\mathbf{q})
        -\mathbf{d}_{t,f,\mathrm{distal}}
    \right),
\end{split}
\end{equation}
where $\mathbf{d}_{f,\mathrm{distal}}^{r}(\mathbf{q})$ and $\mathbf{d}_{t,f,\mathrm{distal}}$ are the unit directions of the final finger segment in the robot and human hands respectively. The weights $w_p$ and $w_d$ balance the position and direction terms.

The coefficient $\alpha_{t,f}$ controls the balance between the full-finger and fingertip losses for finger \(f\) at timestamp \(t\). It is determined by the distance $d_{t,f}$ between the human thumb tip and each non-thumb fingertip:
\begin{equation}
\begin{split}
    \alpha_{t,f}
    ={}& \alpha_{\min}
    +(\alpha_{\max}-\alpha_{\min}) \cdot\operatorname{clip}\!\left(
        \frac{d_{\mathrm{far}}-d_{t,f}}
             {d_{\mathrm{far}}-d_{\mathrm{near}}},
        0,1
    \right),
\end{split}
\end{equation}
where $d_{\mathrm{near}}=0.02\,\mathrm{m}$ and $d_{\mathrm{far}}=0.04\,\mathrm{m}$. TThe adaptive weighting prioritizes fingertip alignment during pinching and overall finger posture when the fingers are spread apart. The thumb coefficient is set to the maximum among the other four fingers. The bounds $0<\alpha_{\min}<\alpha_{\max}<1$ ensure that both losses contribute to the optimization.

We optimize Eq.~\eqref{eq:retargeting} for up to 20 iterations per frame, using the previous frame's solution as initialization. The optimized joint angles are then smoothed using a first-order low-pass filter to improve the temporal smoothness of the joint-angle trajectories.

This retargeting procedure is applied only to human keypoint data used for pretraining. For post-training data collected with the 20-DoF Wuji Hand 2, we directly use the recorded joint angles in each hand’s native joint space, without applying the retargeting procedure described above.

We assess temporal continuity using frame-to-frame changes in wrist-local human keypoints and robot joint angles. Transitions exceeding both the respective absolute threshold of 3 cm or 0.5 rad and a per-episode MAD-based robust z-score of 8 invalidate both adjacent frames. We further compare robot fingertips obtained by forward kinematics with aligned human fingertips, rejecting frames with maximum position error above 9cm, mean position error above 4cm, or wrist-to-tip angular error above $60^\circ$. Each mask is expanded by two frames on either side and combined across both hands with upstream invalid-frame masks.

\subsection{Language Labeling Prompt}
We provide the prompt template used to instruct Qwen3.7-plus to generate hierarchical language annotations for human demonstrations. The template specifies three levels of granularity: an overall task description (coarse), semantically coherent subtasks (medium), and fine-grained action segments (fine), together with corresponding temporal boundaries and standardized action labels.



\newtcolorbox{promptbox}[1]{
    enhanced,
    colback=gray!5,
    colframe=gray!60,
    colbacktitle=gray!30,
    coltitle=black,
    fonttitle=\bfseries,
    title={#1},
    boxrule=0.8pt,
    arc=2mm,
    left=3mm,
    right=3mm,
    top=2mm,
    bottom=2mm,
    titlerule=0pt,
    before skip=0pt,
    after skip=0pt
}

\begin{figure*}[t]
\centering
\begin{promptbox}{Language Labeling Prompt}
\small
\setlength{\parindent}{0pt}
\setlength{\parskip}{4pt}

You are an expert in manipulation analysis and temporal
segmentation. Annotate the human demonstration using
sampled-frame indices from 0 to \texttt{last\_frame}.

\textbf{[Coarse-Level Annotation]}\par
Summarize the overall task in a short phrase without
temporal boundaries.

\textbf{[Medium-Level Annotation]}\par
Divide the video into semantically complete subtasks when
the goal, object instance, or functional stage changes.
Keep actions serving the same goal on the same object
together. Specify the acting hand, object, and relevant locations.

\textbf{[Fine-Level Annotation]}\par
Identify action segments within each subtask and assign
one skill label per segment. Split when the dominant skill
changes, subject to the merging rules below. Segments should
generally span at least 50 sampled frames; shorter segments
are allowed for boundary fragments or essential actions
that cannot be merged.

\textbf{[Temporal Constraints]}\par
Use inclusive intervals
\texttt{[start\_frame, end\_frame]}.
Both medium and fine segments must cover
\texttt{[0, last\_frame]} without gaps or overlaps:
\texttt{next.start\_frame = previous.end\_frame + 1}.
Each fine segment must lie entirely within one medium
segment. Use actual sampled-frame indices rather than
an assumed frame rate.

\textbf{[Action Merging and Visual Grounding]}\par
Merge preparation, repeated attempts, and short transfers
into the main goal-directed action. Do not split continuous
actions or brief adjustments unnecessarily. Distinguish
hand movements from whole-body motion. Label \texttt{Pour}
or \texttt{Water} only when material flow is visible, and
\texttt{Press} only when the target visibly moves or deforms.

\textbf{[Action Vocabulary (excerpt)]}\par
Grasp, Hold, Place, Release, Push, Pull, Press, Open, Close,
Insert, Rotate, Squeeze, Wipe, Pour, Stack, HandOver, Other, \ldots

\textbf{[Output Format]}\par
Return JSON only. Use Chinese descriptions and English skill
labels. Frame boundaries must be integers. The schema below
uses placeholders:

\begin{Verbatim}[fontsize=\footnotesize]
{
  "caption": "<scene and overall activity>",
  "coarse": {"summary": "<overall task>"},
  "medium": [
    {"start_frame": 0, "end_frame": "<int>",
     "description": "<subtask, object, and locations>"}
  ],
  "fine": [
    {"start_frame": 0, "end_frame": "<int>",
     "description": "<acting hand and action>",
     "skill": "<action label>"}
  ]
}
\end{Verbatim}
\end{promptbox}
\vspace{0.5cm}
\caption{\textbf{Illustrative prompt for hierarchical language annotation.}
Core instructions for temporal segmentation and action
annotation are shown; detailed examples and the full
action vocabulary are omitted for brevity.}
\label{fig:annotation_prompt}
\end{figure*}

\end{document}